%% file: main.tex
\pdfoutput=1
\PassOptionsToPackage{numbers,sort&compress}{natbib}
\documentclass{preprint}

\usepackage{amssymb}
\usepackage{booktabs}
\usepackage{colortbl}
\usepackage{float}
\usepackage{multirow}
\usepackage{subcaption}
\hypersetup{
  pdftitle={Video Editing is a Coding Problem: Editing Videos via 3D Scene Programs},
  pdfauthor={Zhengxuan Wei, Hanzhuo Huang, Xinghui Li, Xu Guo, Xunzhi Xiang, Zixuan Duan, Yucheng Wang, Qi Fan}
}

\title{\includegraphics[width=\textwidth]{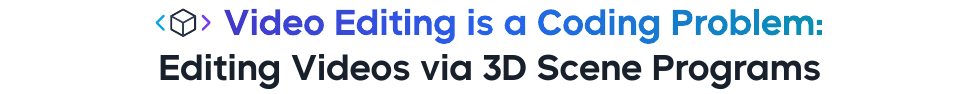}}

\author[1]{Zhengxuan~Wei}
\author[2,\ddagger]{Hanzhuo~Huang}
\author[3]{Xinghui~Li}
\author[3]{Xu~Guo}
\author[1]{Xunzhi~Xiang}
\author[1]{Zixuan~Duan}
\author[4]{Yucheng~Wang}
\author[1,\dagger]{Qi~Fan}

\affiliation[1]{Nanjing University}
\affiliation[2]{ShanghaiTech University}
\affiliation[3]{Tsinghua University}
\affiliation{}
\affiliation[4]{The Hong Kong University of Science and Technology}

\contribution[\ddagger]{Project lead.}
\contribution[\dagger]{Corresponding author.}

\paperinfo[Project Page]{\href{https://nagara214.github.io/video-editing-as-coding/}{\texttt{nagara214.github.io/video-editing-as-coding}}}

\teaser{\includegraphics[width=0.99\linewidth]{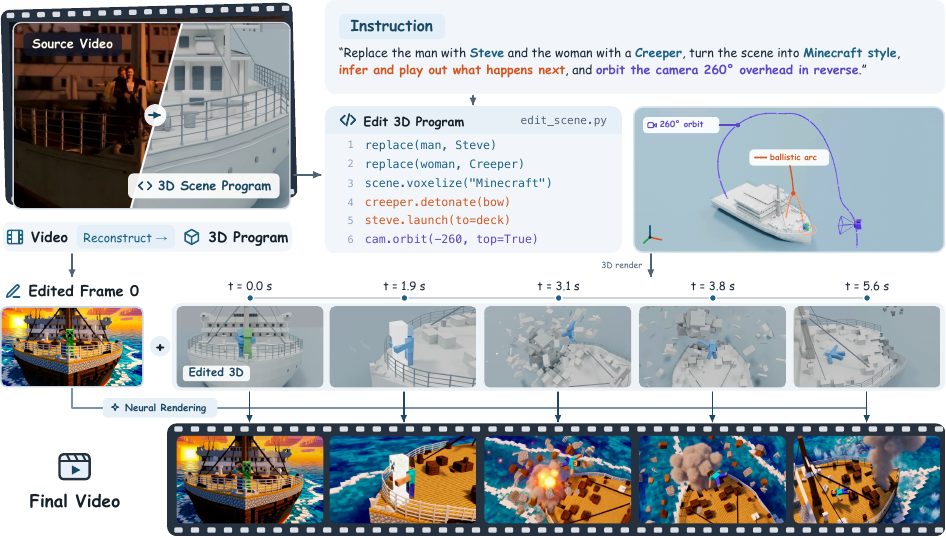}}

\abstract{Instruction-guided video editing requires modifying target content while preserving unrelated structure and motion across time.
  Existing methods edit directly in pixel or latent space, packing 3D geometry, physical dynamics, and multi-step planning implicitly into neural weights.
  As a result, they struggle under viewpoint changes, physics-grounded edits, and multi-instruction edits, and leave errors hard to inspect or fix.
  In contrast, our core idea is to shift video editing from pixels to executable 3D scene code.
  Because code is structured, exact to compute, and the native language of modern LLM coding agents, this interface unlocks long-horizon planning, geometric computation, and physics simulation with no video-editing training.
  We build a two-loop editing workflow driven by general coding agents.
  A reconstruction agent first lifts a source video into a reusable 3D scene program.
  In the inner loop, an editing agent rapidly tests and refines the 3D scene code and edits the first frame as needed, without costly video generation.
  In the outer loop, the agent evaluates the generated video against the editing instruction and uses visual feedback to guide further revisions in the inner loop.
  Ours ranks first among general-purpose video editors on all four public benchmarks, which test instruction following, compositional editing, reasoning, and physical consistency.
}

\begin{document}
\maketitle
\clearpage

\input{sections/1_intro}
\input{sections/2_related}
\input{sections/3_method}
\input{sections/4_experiment}
\input{sections/5_conclusion}

\bibliographystyle{plainnat}
\bibliography{references}

\end{document}

%% file: sections/1_intro.tex
\section{Introduction}
\label{sec:intro}

Video editing aims to change specified content in a source video according to a text prompt while keeping unrelated regions consistent across time.
With recent progress in video diffusion models, pixel-space editing has reached strong visual quality on local appearance changes and global style transfer \citep{jiang2025vace,ju2025editverse,bai2025ditto,he2025openve}.
However, many real-world edits go far beyond changing pixel colors or textures.
For example, changing the camera viewpoint or moving an object requires consistent 3D spatial reasoning \citep{yu2025trajectorycrafter,bai2025recammaster,geom2026geominstr}.
Altering object mass, changing friction, or removing a supporting object requires physical and causal reasoning \citep{motamed2026void,yue2026videophysedit,yue2026phycove}.
Moreover, executing multiple interdependent edits requires multi-step planning while preserving unrelated content \citep{wu2026covebench,long2026coinve}.
In these settings, editing directly in pixel space faces a basic limit.
Raw pixels mix 3D geometry, camera motion, physical dynamics, and surface appearance into a single tensor, making complex reasoning hard to learn and leaving errors hard to locate or fix.

Existing work has mainly focused on stronger conditioning for video generators.
Early methods relied on per-video tuning, attention control, or keyframe propagation to preserve source structure, yet they often fail under large geometric or motion changes \citep{wu2023tuneavideo,qi2023fatezero,geyer2024tokenflow,ku2024anyv2v}.
Recent work trains end-to-end video diffusion models on large paired editing datasets to cover broader text instructions \citep{zi2025senorita,jiang2025vace,wu2025insvie,bai2025ditto,he2025openve,long2026coinve}.
To better handle implicit intent and physical effects, reasoning-enhanced editors pair multimodal language models or chain-of-thought planners with diffusion backbones \citep{yu2025veggie,yang2025videocof,bernini2026bernini,cot2026cotedit,zhou2026thinkv2v,wang2026cow}.
Other methods add explicit geometric or motion signals such as warped optical flow, 3D point tracks, camera trajectories, or geometric boxes to guide spatial alignment and motion \citep{gu2025das,burgert2025gowiththeflow,yu2025trajectorycrafter,bai2025recammaster,geom2026geominstr}.
While these approaches have made substantial progress in visual quality and editing controllability, they still largely rely on a single generative model to handle geometric reasoning, physical interactions, and multi-step editing alongside visual synthesis.
The tight coupling of these capabilities limits their ability to handle complex editing instructions and makes intermediate decisions difficult to inspect, verify, and correct.

In this work, we formulate video editing as a coding problem, harnessing the growing capabilities of coding agents to tackle challenging edits involving 3D geometry, physical interactions, and complex editing instructions.
Rather than training an all-in-one pixel model to handle diverse and complex editing instructions, we express a video as an executable 3D scene program that stores camera motion, object shapes, and animation, separating scene structure from visual appearance.
Executable code is naturally structured, easy to combine, exact to compute, and direct to simulate.
More importantly, code is the native language of modern LLM coding agents, which reason more reliably by writing, running, and revising programs across visual and 3D tasks \citep{gupta2023visual,suris2023vipergpt,wang2024codeact,hu2024scenecraft,gu2025blendergym}.
This allows us to directly leverage the capabilities of existing coding agents without collecting large-scale paired video-editing datasets or training dedicated editing models.
As coding models continue to improve, our framework can naturally inherit their growing capabilities to tackle increasingly complex editing tasks.

Based on this idea, we design a two-loop agent-native video editing workflow that uses executable code as a unified representation for video editing and agent interaction.
Specifically, a reconstruction agent first converts the input video into a reusable executable 3D scene program and extracts the source first frame.
In the inner loop, the editing agent can reason about the intent behind a complex instruction, decompose it into actionable sub-edits, and translate them into executable code that directly modifies the 3D scene.
The editing agent can then quickly render preview frames to evaluate the edited scene for consistency with the instruction.
In the outer loop, the editing agent invokes an external structure-conditioned video renderer and evaluates the generated video against each sub-edit.
If the generated video deviates from the editing instruction, the editing agent returns to the inner loop to refine its edits based on visual feedback.

Our contributions are summarized as follows:
\begin{itemize}
  \interlinepenalty=10000
  \item We shift video editing from pixel mapping to editing executable 3D scene code, unlocking the planning, geometric, physics, and scaling strengths of general coding agents.
  \item We build a two-loop agent-native video editing workflow that enables coding agents to translate complex instructions into executable 3D scene edits, rapidly verify the edits through visual previews, and refine them based on visual feedback from the generated video.
  \item We achieve leading performance across four public benchmarks covering general, compositional, reasoning, and physics-grounded video editing \citep{chen2026ivebench,wu2026covebench,yue2026videophysedit,zhou2026thinkv2v}, clearly outperforming strong pixel-space baselines.
\end{itemize}

%% file: sections/2_related.tex
\section{Related Work}
\label{sec:related}

\subsection{Instruction-Guided Video Editing}
\label{sec:rw_ive}

Early diffusion video editors relied on per-video tuning or training-free attention and feature control to preserve source structure \citep{wu2023tuneavideo,qi2023fatezero,geyer2024tokenflow}, while keyframe-based pipelines edit selected frames with image editors and propagate them through image-to-video models \citep{ku2024anyv2v,wang2026ave}.
To support broader text instructions, recent work trains end-to-end video diffusion models directly in pixel or latent space using scaled paired editing datasets, unpaired in-context pretraining, or image-to-video transfer \citep{cheng2024insv2v,zi2025senorita,jiang2025vace,wu2025insvie,tan2025omnivideo,ju2025editverse,liao2025icve,bai2025ditto,he2025openve,zhang2025reco,chen2026vino,lin2026kiwi,pan2026omniweaving,long2026coinve,qu2026vincienext,xie2026i2vt}.
Recent benchmarks further assess how faithfully these models follow complex instructions involving multiple edits \citep{chen2026ivebench,wu2026covebench}.

To address these challenges, several recent editors integrate multimodal language models, chain-of-thought planning, or reward optimization to enhance reasoning about intent and physical consequences \citep{yu2025veggie,yang2025videocof,cong2025viva,bernini2026bernini,cot2026cotedit,zhou2026thinkv2v,wang2026cow}.
While these methods improve text understanding and visual quality, they still execute edits through a single-pass neural mapping in pixel or latent space.
Our work instead moves editing reasoning into executable 3D scene code.

\subsection{Structure-Guided Video Editing}
\label{sec:rw_struct}

Beyond raw text conditioning, many methods guide video editing with explicit motion or geometric signals.
Warped optical flow noise, 3D point tracks, camera trajectories, point-cloud projection, and geometric bounding boxes enable fine-grained motion, object-layout, and viewpoint control \citep{gu2025das,burgert2025gowiththeflow,fan2026pointtracks,yu2025trajectorycrafter,bai2025recammaster,geom2026geominstr}.
In addition to geometric and motion control, recent studies explore how to preserve physical consistency when edits alter object interactions.
Existing methods simulate rigid-body dynamics~\citep{yue2026videophysedit} or learn to predict the physical consequences of object removal~\citep{motamed2026void}.
Recent benchmarks further extend the evaluation to diverse material dynamics \citep{yue2026phycove}.

Closest to our work are concurrent systems that connect language agents with structured 3D representations.
Causal Dioramas~\citep{shen2026causal} performs edits through interventions on a concept graph, while ProxyEditor~\citep{zheng2026proxyeditor} constructs edit-specific 3D proxies that capture only local structural changes.
Jones et al.~\citep{jones2026articulated} focus on authoring and editing articulated motion from static images.
In contrast, we reconstruct a reusable, executable 3D scene program directly from real videos, enabling general coding agents to perform open-ended edits and iteratively refine them through a two-loop visual feedback mechanism.

\subsection{Coding Agents for Visual Tasks}
\label{sec:rw_agents}

Visual programming and executable code actions show that language models reason more reliably when they write and run programs \citep{gupta2023visual,suris2023vipergpt,wang2024codeact}.
This idea has driven coding agents for procedural 3D scene construction and graphics editing \citep{sun20233dgpt,hu2024scenecraft,gu2025blendergym,ye2026code4scene}, as well as code-driven video generation that writes 3D or visual programs to guide video synthesis \citep{lv2024gpt4motion,chen2025code2video,li2026videococo,wang2026videocoder,zheng2026vibevideoagent,chen2026videorsi,yan2026cinecoder,ji2026codev,dutt2026program2video}.

Extending beyond video generation, recent studies explore how coding agents can reconstruct and edit programs from rendered animations and motion graphics~\citep{yao2026vedit,kwan2026reelcodebench}, as well as perform video post-production through code~\citep{yu2026vivid}.
In contrast, we leverage general coding agents to perform open-ended editing of real-world videos through executable 3D scene programs.

%% file: sections/3_method.tex
\section{Method}
\label{sec:method}

\begin{figure*}[t]
  \centering
  \includegraphics[width=\textwidth]{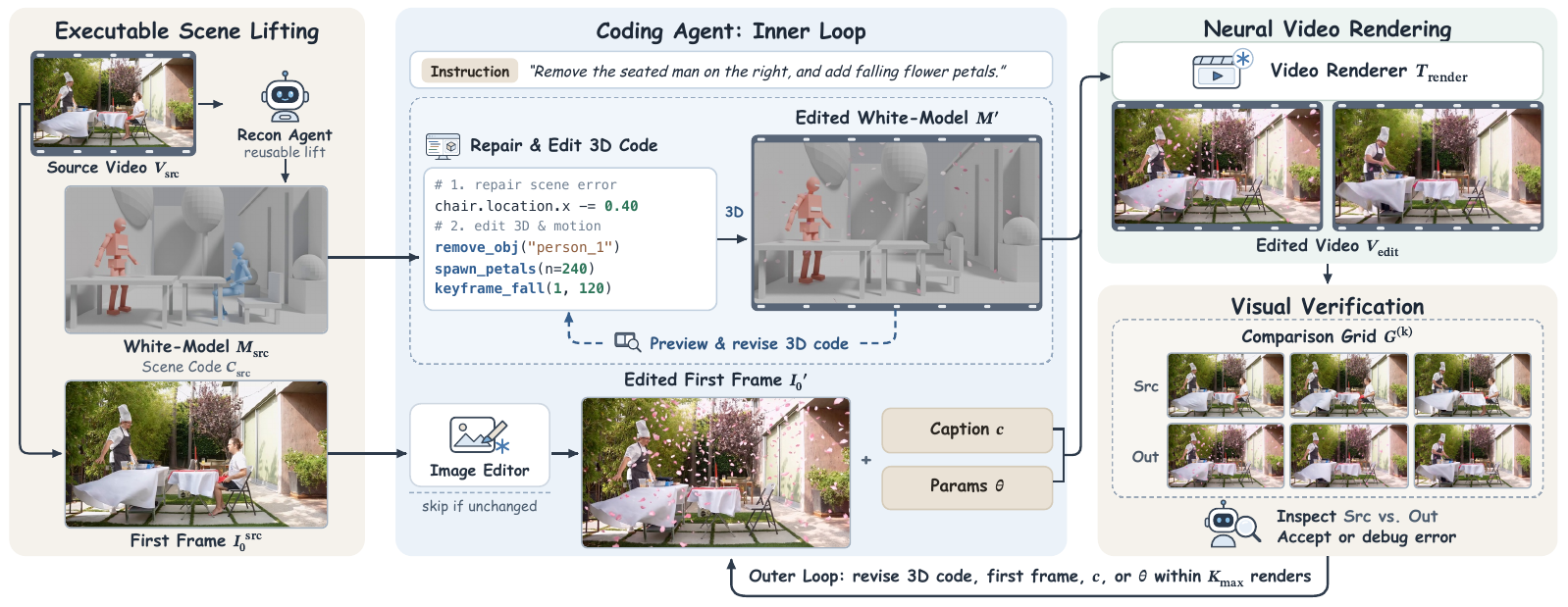}
  \caption{Overview of our code-centric video editing framework. A reconstruction agent lifts the source video into a reusable 3D scene program and first frame. In the inner loop, a coding agent repairs and edits the 3D scene code and updates the first frame as needed. In the outer loop, a frozen video renderer synthesizes the edited video, and visual feedback guides refinement within at most $K_{\max}$ renders.}
  \label{fig:overview}
\end{figure*}

\subsection{Overview}
\label{sec:method_overview}

Given a source video $V_{\mathrm{src}}$ and a text instruction $q$, video editing aims to produce a target video $V_{\mathrm{edit}}$ that follows $q$ while keeping unrelated content unchanged.
Instead of mapping pixels directly from $V_{\mathrm{src}}$ and $q$ to $V_{\mathrm{edit}}$, we express a video as an executable scene state $\mathcal{S} = \{\mathcal{C}, I_0\}$.
Here, $\mathcal{C}$ is an executable 3D scene program that stores camera motion, 3D object shapes, and animation, while $I_0$ is the first video frame that defines surface colors, materials, lighting, and visual style.
Rendering $\mathcal{C}$ produces a structural white-model video $M = \mathcal{R}(\mathcal{C})$.

As shown in Figure~\ref{fig:overview}, a general coding agent drives the full editing process through the following flow:
\begin{equation}
  \begin{tikzpicture}[baseline=(result.base),inner sep=0pt,outer sep=0pt,
                      every node/.style={anchor=base west}]
    \node (source) at (0,0) {$\displaystyle
      V_{\mathrm{src}}
      \xrightarrow{\;\mathcal{A}_{\mathrm{recon}}\;}
      \mathcal{S}_{\mathrm{src}}=\{\mathcal{C}_{\mathrm{src}}, I_0^{\mathrm{src}}\}$};
    \node (inner) at ([xshift=.28em]source.base east) {$\displaystyle
      \xrightarrow{\qquad\mathcal{A}_{\mathrm{edit}},\,q\qquad}$};
    \node (edited) at ([xshift=.28em]inner.base east) {$\displaystyle
      \mathcal{S}'=\{\mathcal{C}', I_0'\}$};
    \node (outer) at ([xshift=.28em]edited.base east) {$\displaystyle
      \xrightarrow{\quad\mathcal{T}_{\mathrm{render}},\,c\quad}$};
    \node (result) at ([xshift=.28em]outer.base east) {$V_{\mathrm{edit}}.$};
    \coordinate (returns) at ([xshift=-3.34em,yshift=1.1em]source.base east);
    \coordinate (retry) at ([xshift=.32em]returns);
    \coordinate (revise) at ([xshift=-.32em]returns);
    \coordinate (preview) at ([xshift=3.19em]edited.base west);
    \coordinate (output) at ([xshift=-.30em]result.base);
    \coordinate (shortloop) at ([yshift=.83em]returns);
    \coordinate (longloop) at ([yshift=1.12em]shortloop);
    \begin{scope}[->,>=stealth,rounded corners=2pt,line width=.45pt,
                  loop label/.style={midway,anchor=south,yshift=1.5pt,font=\scriptsize}]
      \draw (preview |- returns) -- (preview |- shortloop)
        -- node[loop label]{Inner Loop} (retry |- shortloop) -- (retry);
      \draw (output |- returns) -- (output |- longloop)
        -- node[loop label]{Outer Loop} (revise |- longloop) -- (revise);
    \end{scope}
  \end{tikzpicture}
  \label{eq:pipeline}
\end{equation}
In Equation~\ref{eq:pipeline}, the source video is first converted by a reconstruction agent $\mathcal{A}_{\mathrm{recon}}$ into an initial executable scene program $\mathcal{C}_{\mathrm{src}}$ along with its source first frame $I_0^{\mathrm{src}}$.
Next, an editing coding agent $\mathcal{A}_{\mathrm{edit}}$ carries out the edit through an inner loop and an outer loop.
In the inner loop, the agent checks the scene code, edits the 3D scene through scripts to satisfy the editing instruction~$q$, and updates the first frame if needed.
In the outer loop, the agent calls an external video renderer $\mathcal{T}_{\mathrm{render}}$ to generate realistic pixels using a caption $c$, checks the rendered video against the instruction, and returns to the inner loop to fix errors when needed.

\subsection{Executable Scene Representation}
\label{sec:method_repr}

To edit real videos as code, we first convert $V_{\mathrm{src}}$ into an executable 3D scene file $\mathcal{C}_{\mathrm{src}}$ using an agent-based video-to-3D reconstruction pipeline~\citep{chang2026mave}.
To facilitate scene understanding and subsequent editing, we also provide the editing agent with a lightweight observation context $\mathcal{O}_{\mathrm{src}}$, defined as follows:
\begin{equation}
  \mathcal{O}_{\mathrm{src}} = \big\{\mathrm{Info}(\mathcal{C}_{\mathrm{src}}),\, I_0^{\mathrm{src}},\, \mathrm{Grid}(V_{\mathrm{src}}),\, \mathrm{Grid}(M_{\mathrm{src}})\big\},
  \qquad
  M_{\mathrm{src}} = \mathcal{R}(\mathcal{C}_{\mathrm{src}}).
  \label{eq:repr}
\end{equation}
In Equation~\ref{eq:repr}, $\mathrm{Info}(\mathcal{C}_{\mathrm{src}})$ lists object names, bounding boxes, camera settings, and keyframes.
$\mathrm{Grid}(\cdot)$ uniformly samples video frames and arranges them into a grid for direct visual comparison between the source video and its white-model rendering.

This representation separates 3D structure, motion, and visual appearance.
Once reconstructed, the scene program $\mathcal{C}_{\mathrm{src}}$ can be reused across different editing instructions and iteratively modified for multi-turn editing.

\subsection{Agentic Code Editing}
\label{sec:method_inner}

Given the user instruction $q$ and the observation context $\mathcal{O}_{\mathrm{src}}$, the coding agent first works in an inner loop over code and images before running the slow video renderer.
This loop consists of four steps.

\paragraph{Instruction Breakdown and Scene Check.}
The agent first breaks $q$ into a clear list of sub-edits $\mathcal{Q} = \{q_1, \dots, q_m\}$ so that no part of a complex instruction is missed.
It then reads the scene summary $\mathrm{Info}(\mathcal{C}_{\mathrm{src}})$ and compares the source video grid $\mathrm{Grid}(V_{\mathrm{src}})$ against the initial white-model grid $\mathrm{Grid}(M_{\mathrm{src}})$.
Based on this comparison, the agent checks whether all objects relevant to the editing instruction have been correctly reconstructed.

\paragraph{Targeted Scene Repair.}
To prevent reconstruction errors from compromising edit quality, the agent repairs the parts of the scene relevant to the requested edit.
Based on the preceding visual check, the agent uses densely sampled frames from $V_{\mathrm{src}}$ and camera parameters from $\mathcal{C}_{\mathrm{src}}$ to write a script that repairs the 3D scene by modifying its code.
The agent then verifies the repair by comparing preview renders with the source video.

\paragraph{Open-Ended Scene Code Editing.}
We enable open-ended video editing by composing multiple 3D scene edits through executable code.
The editing agent translates the sub-edits into a single executable script that can jointly modify object geometry, spatial layout, camera trajectories, motion, and physical interactions without relying on predefined editing templates.
After executing the script, the agent renders a white-model video $M'$ and inspects preview frames to verify that the combined edits satisfy the editing instruction.

\paragraph{Conditional First-Frame Editing.}
To provide the video renderer with an appearance reference consistent with the editing instruction, the agent selectively updates the first frame.
Specifically, the agent identifies the sub-edits that affect the first frame and integrates them into a detailed description $p_0$ of the target image, while preserving unrelated visual content.
The agent then invokes an external image editor $\mathcal{T}_{\mathrm{img}}$ to perform the update, as shown in Equation~\ref{eq:first_frame}:
\begin{equation}
  I_0' =
  \begin{cases}
    \mathcal{T}_{\mathrm{img}}(I_0^{\mathrm{src}}, p_0), & \text{if the first frame changes,} \\
    I_0^{\mathrm{src}}, & \text{otherwise.}
  \end{cases}
  \label{eq:first_frame}
\end{equation}
The agent visually verifies the edited first frame for consistency with both the editing instruction and the edited 3D scene before proceeding to video rendering.

\subsection{Rendering and Visual Verification}
\label{sec:method_outer}

Once the edited white-model video $M'$ and first frame $I_0'$ pass the inner-loop check, the agent enters the outer loop to generate and check the final video conditioned on a caption $c$.

\paragraph{External Video Renderer.}
The editing agent invokes a pretrained structure-conditioned video renderer as an external tool $\mathcal{T}_{\mathrm{render}}$ to generate the edited video.
At outer-loop round $k \in \{1, \dots, K_{\max}\}$, the tool produces a candidate video and a side-by-side comparison grid:
\begin{equation}
  \hat{V}^{(k)} = \mathcal{T}_{\mathrm{render}}\!\left(M'^{(k)},\, I_0'^{(k)},\, c^{(k)},\, \theta^{(k)}\right),
  \qquad
  G^{(k)} = \big\{\mathrm{Grid}(V_{\mathrm{src}}),\, \mathrm{Grid}(\hat{V}^{(k)})\big\}.
  \label{eq:render}
\end{equation}
As shown in Equation~\ref{eq:render}, the video renderer is accessed through a unified tool interface, allowing our framework to accommodate different video generation models.
Depending on the editing requirements, the agent can adjust the rendering hyperparameters $\theta^{(k)}$ and invoke additional tools such as FFmpeg for post-processing operations, including cuts, fades, speed adjustments, and text overlays.

\paragraph{Visual Verification and Debugging.}
In the outer loop, the agent uses visual feedback from the rendered video to verify the intended edits and guide further refinement in the inner loop.
Each call to $\mathcal{T}_{\mathrm{render}}$ returns the comparison grid $G^{(k)}$ showing sampled frames from $V_{\mathrm{src}}$ and $\hat{V}^{(k)}$.
The agent checks $G^{(k)}$ against its sub-edit list $\mathcal{Q}$.
If all requested edits succeed cleanly, the agent stops right away without using another render call.
If a clear failure occurs, such as a missed edit, broken occlusion, frozen motion, or visual artifacts, and render budget remains, the agent diagnoses the cause and updates the scene state, caption, and rendering hyperparameters through another inner-loop pass:
\begin{equation}
  \big(\mathcal{S}'^{(k+1)},\, c^{(k+1)},\, \theta^{(k+1)}\big) = \mathcal{A}_{\mathrm{edit}}\!\left(\mathcal{S}'^{(k)},\, c^{(k)},\, \theta^{(k)},\, G^{(k)},\, \mathcal{Q}\right).
  \label{eq:debug}
\end{equation}
Following the update in Equation~\ref{eq:debug}, the agent renders and evaluates a new candidate video and selects the one that best satisfies the editing instruction as $V_{\mathrm{edit}}$.

%% file: sections/4_experiment.tex
\section{Experiments}
\label{sec:experiments}

\subsection{Experimental Setup}
\label{sec:exp_setup}

\paragraph{Implementation Details.}
For executable scene reconstruction, we run MAVE~\citep{chang2026mave} to convert each source video into a reusable Blender 4.5 scene file.
For the editing coding agent, we use DeepSeek-V4.1-Flash to inspect visual comparison grids, run Python scripts inside headless Blender, and control all external tools.
When an edit modifies appearance, layout, or camera viewpoint in the first frame, the agent calls MiniMax-H3-Image, and otherwise reuses the original first frame directly.
The editing agent invokes the undistilled 30-step SolarRenderer~\citep{fang2026solar} as an external video renderer.
It is built on MiniMax-H3 Ref2VA with a lightweight structural control adapter.
We limit the outer loop to $K_{\max} = 2$ render calls per video.
This renderer exposes a structural guidance schedule parameter $u \in [0, 1]$ controlling the fraction of denoising steps conditioned on the white-model video, which the coding agent selects and adjusts based on the edit instruction and visual feedback.

\paragraph{Benchmarks and Evaluation Protocols.}
We evaluate on four public benchmarks spanning general, compositional, reasoning-intensive, and physics-grounded video editing.
IVEBench-Short~\citep{chen2026ivebench} tests general instruction-guided video editing across eight task categories using twelve official metrics aggregated into Video Quality VQ, Instruction Compliance IC, Video Fidelity VF, and overall Total score.
CoVEBench~\citep{wu2026covebench} evaluates complex multi-instruction editing where several coupled edits must be carried out simultaneously while preserving unrelated content, measured by official checklist scores UAS, IFS, VRS, and SEM alongside perceptual quality VQR.
ThinkV2V-Bench~\citep{zhou2026thinkv2v} tests implicit semantic and causal reasoning across five editing categories using MLLM-graded instruction compliance, consistency, and visual quality.
PCVE-RigidBench~\citep{yue2026videophysedit} evaluates rigid-body physics video editing with simulated ground-truth trajectories, scored by Physical Edit Score PES, Trajectory Error TE, Mask IoU, FVD, PSNR, SSIM, LPIPS, and CLIP similarity.

To prevent any information leakage, we hide all dataset-provided target video descriptions on CoVEBench and ThinkV2V-Bench so that our agent receives only the source video and the raw user instruction.
On ThinkV2V-Bench, published baseline scores were obtained with Gemini-2.5-Pro-Preview, which has since been deprecated.
We therefore evaluate our outputs with the exact official evaluation prompt and parsing script using Gemini-3.1-Pro-Preview.
Notably, Gemini-3.1-Pro-Preview grades substantially more strictly, assigning zero scores of 5 across all 921 sub-scores and compressing effective ratings into the 2 to 4 range, making our reported score a conservative lower bound relative to published baselines.

\subsection{Main Quantitative Results}
\label{sec:exp_main}

\input{tables/tab_ivebench}
\input{tables/tab_covebench}

\paragraph{General Instruction-Guided Editing.}
Table~\ref{tab:ivebench} compares our framework against open-source and recent pixel-space editors on IVEBench-Short.
Our method achieves a Total score of 76.9, ranking first overall and outperforming the strongest baseline I2VT-14B by 5.4 points, Bernini-R-14B by 5.9 points, AVE by 6.3 points, and Ditto by 10.1 points.
The largest margin comes from Instruction Compliance, where our method reaches 66.1 and exceeds I2VT-14B by 10.1 points while also ranking first in Video Fidelity at 82.9 and second in Video Quality at 81.6.
Pixel-space editors often trade preservation for stronger edit adherence on geometric, viewpoint, or counting instructions.
By executing structural edits in 3D Blender code and updating the first frame only when needed, our agent satisfies complex instructions without drifting unrelated motion or appearance.

\paragraph{Compositional Multi-Instruction Editing.}
Table~\ref{tab:covebench} reports results on CoVEBench across open-source pixel editors, commercial systems, and concurrent agent-driven structured editing.
Our framework achieves the best overall Avg. Rank of 2.00 together with the highest UAS of 83.9, the highest IFS of 95.7, and the highest VQR of 4.45 among all methods, surpassing leading commercial pixel editors such as Seedance 2.0, Wan2.7, HappyHorse 1.0, and Kling 3.0 Omni by 24.3 to 30.6 points on UAS.
In particular, compared directly with MiniMax H3, which shares the same underlying video generation backbone, our method raises UAS from 62.0 to 83.9, IFS from 78.7 to 95.7, VRS from 81.0 to 89.5, SEM from 91.4 to 92.7, and VQR from 4.11 to 4.45, improving Avg. Rank from 5.67 to 2.00.
This same-backbone comparison confirms that the improvement comes from shifting editing reasoning into executable code rather than from a stronger video backbone.
Compared with the concurrent structured-agent baseline Causal Dioramas~\citep{shen2026causal}, which relies on Claude Opus 5.5 over a concept graph, our method achieves a better Avg. Rank of 2.00 versus 3.00, 4.1 points higher UAS, 4.0 points higher IFS, and 0.22 higher VQR using the lighter DeepSeek-V4.1-Flash model, while maintaining comparable VRS and SEM.

\input{tables/tab_thinkv2v}
\input{tables/tab_pcve}

\paragraph{Reasoning-Intensive Video Editing.}
Table~\ref{tab:thinkv2v} presents results on ThinkV2V-Bench across five implicit reasoning categories.
Even under the stricter Gemini-3.1-Pro-Preview judge, our method reaches an Overall score of 3.17, outperforming the best published baseline ThinkV2V at 2.61 by 0.56 points and ICVE at 2.52 by 0.65 points.
Our approach ranks first on four of the five categories, including Background Change at 2.81, Local Change at 3.23, Local Remove at 3.29, and Local Add at 3.19, where resolving implicit spatial and causal intent requires multi-step planning before rendering pixels.
On Global Style, our method is also competitive with Ditto~\citep{bai2025ditto} and ThinkV2V~\citep{zhou2026thinkv2v}, which were trained on large-scale paired video data.

\paragraph{Physics-Grounded Video Editing.}
Table~\ref{tab:pcve} reports quantitative physical editing results on PCVE-RigidBench.
We separate the task-specific physical editor VideoPhysEdit~\citep{yue2026videophysedit} from general-purpose video editors, since VideoPhysEdit builds a dedicated rigid-body parameter optimizer restricted to rigid-body physics, whereas general-purpose editors handle open instructions with a single model.
Every other general-purpose open-source and commercial editor produces a negative PES between $-0.120$ and $-0.042$ and trajectory errors above 144 pixels, staying close to the unedited video.
Because most pixels in each frame belong to static backgrounds, leaving the video nearly unchanged allows Seedance 2.5 to retain high pixel-level PSNR and SSIM despite failing the requested physical change.
In contrast, our single general-purpose framework reaches a positive PES of 0.439, cuts trajectory error by more than half to 67.92 pixels, lifts Mask IoU to 0.428, and achieves the lowest FVD overall at 184.52, surpassing even the rigid-body specialist VideoPhysEdit at 204.92.
Because our renderer synthesizes the output purely from the edited 3D scene and first frame without copying source video pixels, pixel-aligned PSNR and SSIM are slightly lower than near-identity outputs, yet our method still outperforms same-backbone MiniMax H3 across PES, TE, Mask IoU, FVD, PSNR, LPIPS, and CLIP similarity.

\subsection{Qualitative Results}
\label{sec:exp_qual}

\begin{figure*}[t!]
  \centering
  \includegraphics[width=\textwidth]{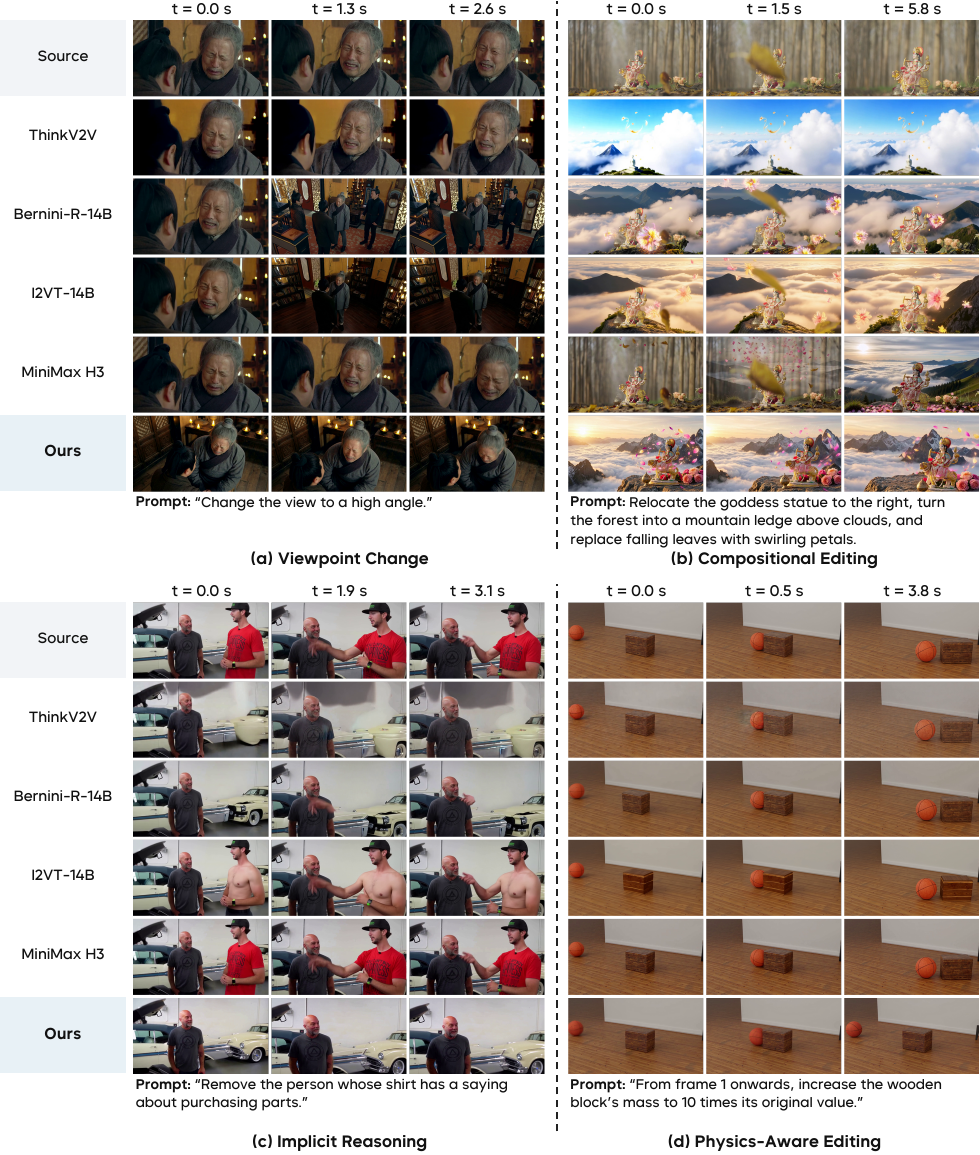}
  \caption{Qualitative comparison across four benchmarks at three synchronized timestamps per clip, showing viewpoint change on IVEBench-Short in panel a, multi-instruction editing on CoVEBench in panel b, implicit referring removal on ThinkV2V-Bench in panel c, and rigid-body physics editing on PCVE-RigidBench in panel d. Editing 3D scene code preserves geometry, composition, and physical dynamics where pixel-space baselines fail.}
  \label{fig:qual}
\end{figure*}

Figure~\ref{fig:qual} compares our framework against four recent video editing baselines across all four evaluation suites.
In Figure~\ref{fig:qual}a, elevating an eye-level close-up into a high-angle perspective requires coherent 3D geometry for both speakers and the candlelit room from the first frame.
ThinkV2V and same-backbone MiniMax H3 leave the camera viewpoint unchanged, while Bernini-R-14B and I2VT-14B keep the first frame eye-level before cutting abruptly to distant rooms with mismatched subjects.
In contrast, our framework elevates the reconstructed 3D camera directly and maintains a continuous high-angle view of both characters with consistent lighting throughout the clip.
In Figure~\ref{fig:qual}b, jointly shifting composition, replacing the forest with a high-altitude sea of clouds, and swapping falling leaves for swirling petals breaks every pixel-space baseline.
ThinkV2V collapses the goddess statue into a distant silhouette, Bernini-R-14B and I2VT-14B leave the statue centered and retain the large falling leaf across the lens, and same-backbone MiniMax H3 remains in the forest with the falling leaf through the first half before fading to dark clouds without shifting the statue.
By modifying explicit 3D scene placement, environment backdrops, and particle trajectories, our framework relocates the statue to the right from the first frame under consistent mountain lighting with swirling petals.
In Figure~\ref{fig:qual}c, identifying which speaker to delete requires reading the printed slogan on both shirts to match the reference to purchasing parts.
ThinkV2V smudges the garage wall dark gray and warps the classic car behind the removed speaker, Bernini-R-14B leaks disembodied hand artifacts onto the remaining speaker whenever the removed arm crosses in front, I2VT-14B removes only the red shirt instead of the person, and same-backbone MiniMax H3 leaves the target speaker untouched.
Our coding agent resolves the target from the shirt text and removes only the right speaker cleanly across every frame while reconstructing the white wall and vintage car behind him.
In Figure~\ref{fig:qual}d, increasing the wooden block's mass tenfold modifies an invisible physical parameter without altering the initial frame.
ThinkV2V, Bernini-R-14B, I2VT-14B, and same-backbone MiniMax H3 all reproduce the source collision and push both the basketball and wooden block to the far right.
Our framework updates the rigid-body mass directly in Blender and simulates the impact, keeping the heavy block nearly stationary near the center while the basketball rebounds cleanly to the far left.

\subsection{Analysis}
\label{sec:exp_analysis}

\input{tables/tab_agent_behavior}
\input{tables/tab_complexity_scaling}

\paragraph{Adaptive Coding Behavior and Loop Efficiency.}
Table~\ref{tab:agent_behavior} summarizes the execution statistics of our coding agent across all 1,067 test videos.
Without any task-specific routing rules, the agent adjusts its editing strategy to the demands of each benchmark.
It writes 3D scene scripts on 98.4\% of PCVE-RigidBench clips and 94.5\% of CoVEBench clips, where physics and multi-object layout changes dominate, while skipping 3D code on 28.4\% of IVEBench-Short clips that mainly involve global appearance or style changes.
Similarly, the agent automatically skips first-frame image editing on 79.8\% of PCVE-RigidBench clips, because changing hidden physical parameters such as mass or initial velocity leaves the opening frame unchanged, whereas it edits the first frame on 94.1\% of CoVEBench clips.
Across all four suites, visual verification adds minimal compute overhead, averaging 1.11 render calls per video.
When a second render is triggered on 116 clips, the agent adopts the revised pass in 78.4\% of cases and retains the initial render otherwise to avoid regression.
We also separate the LLM API cost of one-time 3D scene encoding, reported as \textit{Recon.}, from per-instruction code editing, reported as \textit{Edit}, in Table~\ref{tab:agent_behavior} under standard DeepSeek-V4.1-Flash API rates, with off-peak rates 50\% lower.
Scene encoding stays consistently inexpensive at \$0.06 to \$0.07 per unique source video and is amortized whenever multiple edits share the same source clip, spanning 160 unique videos across 237 CoVEBench edits and 20 unique videos across 129 PCVE-RigidBench edits.
Per-case editing cost scales naturally with reasoning and simulation effort, from \$0.08 on IVEBench-Short to \$0.13--\$0.14 on ThinkV2V-Bench and CoVEBench and \$0.29 on PCVE-RigidBench, yielding an amortized average total LLM cost of only \$0.18 per video across all 1,067 evaluated clips.

\paragraph{Scaling with Compositional Complexity.}
Table~\ref{tab:complexity_scaling} breaks down our CoVEBench performance by the number of coupled edit operations required in each clip across all 237 videos.
Rather than degrading as instructions accumulate, code-based editing stays stable across the entire complexity range.
On the hardest group with 6 to 9 simultaneous operations, our framework maintains 84.6 UAS, 97.1 IFS, 90.5 VRS, and 93.1 SEM, matching or exceeding its scores on simpler 1 to 2 operation clips.
Because each sub-edit is written and verified as explicit Python operations on the shared 3D scene program, adding more requirements does not crowd out earlier edits during pixel synthesis.

\subsection{Applications}
\label{sec:exp_applications}

\begin{figure*}[t!]
  \centering
  \includegraphics[width=0.96\textwidth]{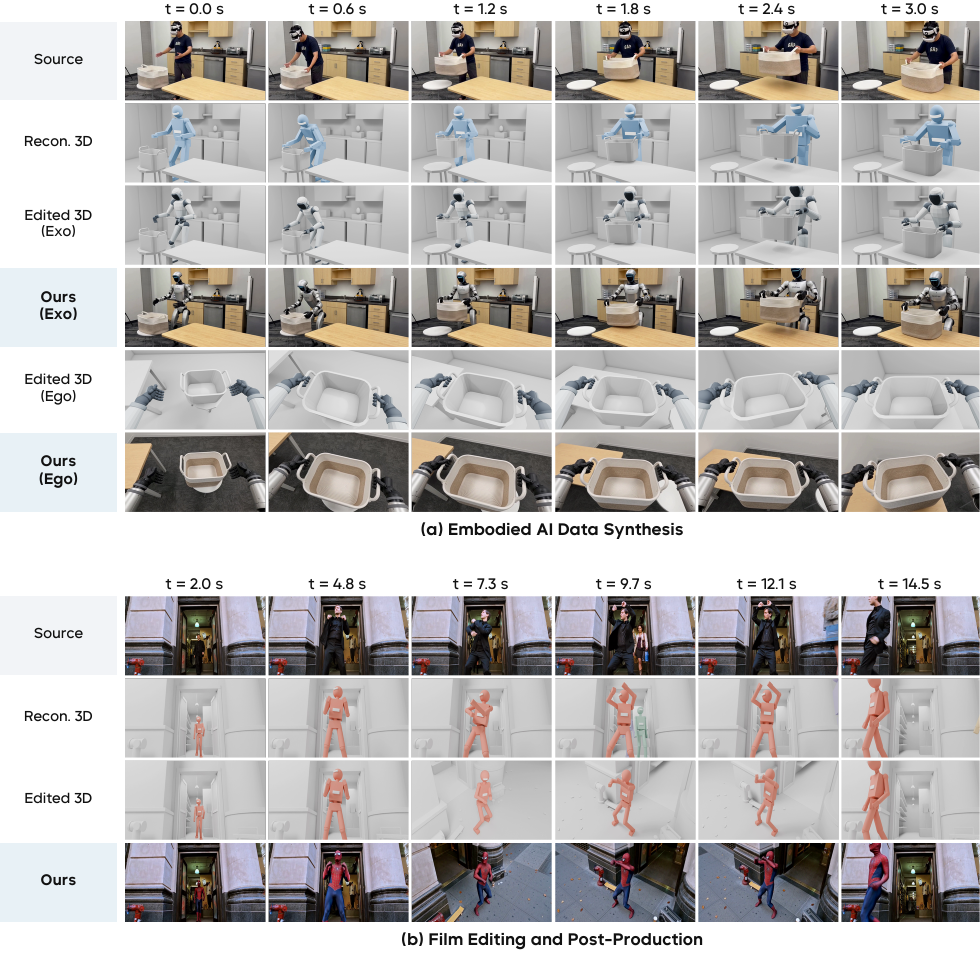}
  \caption{Downstream applications across six synchronized frames per sequence. Panel a shows embodied AI data synthesis, lifting and retargeting a human demonstration into an articulated humanoid robot across paired third-person Exo and first-person Ego views. Panel b shows film editing, restyling a single fixed-camera shot with character, prop, and three-camera cut edits.}
  \label{fig:applications}
\end{figure*}

Beyond benchmark editing tasks, representing real videos as executable 3D scene programs unlocks practical downstream workflows that require precise geometric control, physical contact, and multi-camera consistency.
Figure~\ref{fig:applications} highlights two representative applications driven by the same code-centric pipeline.

\paragraph{Embodied AI Data Synthesis.}
Collecting real-world humanoid robot demonstrations, especially synchronized exocentric and egocentric observations for visuomotor policy learning, is costly and hardware-bound, whereas human videos are abundant.
As shown in Figure~\ref{fig:applications}a, starting from a single third-person clip of a person carrying a laundry basket from a stool to a table, our framework reconstructs the room layout, furniture, and basket trajectory with raised side handles in Blender.
Editing the 3D scene code replaces the human with an articulated humanoid robot whose dual arms are solved via inverse kinematics so both dexterous hands firmly grasp the basket handles throughout lifting, carrying, and placement.
Because the edited scene is a complete 3D program, rendering structural white-models from both the original third-person camera and a virtual head-mounted egocentric camera produces geometrically consistent Exo and Ego guidance in one pass.
Conditioned on geometry-aligned first frames, the neural renderer synthesizes paired third-person and first-person humanoid demonstration videos that preserve room structure, object trajectory, and hand--handle contact.

\paragraph{Film Editing and Post-Production.}
Professional film post-production frequently couples character restyling, crowd cleanup, 3D set dressing, and multi-camera editing across long takes, which remains out of reach for single-pass pixel editors.
Figure~\ref{fig:applications}b illustrates a 17-second, 408-frame single-camera street performance lifted into an executable Blender scene.
Through four concise Python operations in \texttt{scene.py}, the agent assigns a Spider-Man appearance reference while keeping the exact reconstructed choreography untouched, hides the reconstructed background shoppers, places a calibrated 3D skateboard and boombox on the sidewalk, and binds timeline camera markers at the clap beat to switch smoothly across original, high-left, and high-right viewpoints.
Rendering from this shared 3D program yields a coherent multi-camera sequence with consistent actor identity, clean crowd removal, and 3D-grounded props across every camera cut.

%% file: tables/tab_ivebench.tex
\begin{table}[t]
\centering
\caption{Quantitative results on IVEBench-Short. Scores are scaled by 100 following the official protocol. Best results are bold; second-best are underlined.}
\label{tab:ivebench}
\small
\setlength{\tabcolsep}{10pt}
\begin{tabular}{lcccc}
\toprule
Method & VQ $\uparrow$ & IC $\uparrow$ & VF $\uparrow$ & Total $\uparrow$ \\
\midrule
VideoCoF~\citep{yang2025videocof} & 71.4 & 25.5 & 61.6 & 52.9 \\
AnyV2V~\citep{ku2024anyv2v} & 72.7 & 41.7 & 58.6 & 57.7 \\
Omni-Video~\citep{tan2025omnivideo} & 78.2 & 43.6 & 54.1 & 58.7 \\
ICVE~\citep{liao2025icve} & 71.3 & 45.4 & 64.4 & 60.3 \\
VACE~\citep{jiang2025vace} & 79.8 & 25.4 & \underline{82.6} & 62.6 \\
Lucy-Edit-Dev & \textbf{82.1} & 33.9 & 74.6 & 63.5 \\
InsV2V~\citep{cheng2024insv2v} & 79.6 & 38.6 & 81.9 & 66.7 \\
Ditto~\citep{bai2025ditto} & 78.1 & 49.1 & 73.0 & 66.8 \\
AVE~\citep{wang2026ave} & \textbf{82.1} & 49.7 & 80.0 & 70.6 \\
Bernini-R-14B~\citep{bernini2026bernini} & 78.7 & 53.7 & 80.3 & 71.0 \\
I2VT-14B~\citep{xie2026i2vt} & 78.4 & \underline{56.0} & 80.3 & \underline{71.5} \\
\midrule
\rowcolor{themehighlight}
\textbf{Ours} & \underline{81.6} & \textbf{66.1} & \textbf{82.9} & \textbf{76.9} \\
\bottomrule
\end{tabular}
\end{table}

%% file: tables/tab_covebench.tex
\begin{table}[t]
\centering
\caption{Quantitative results on CoVEBench. Avg.\ Rank averages ranks across UAS, SEM, and VQR; dashes indicate direct video models without an external LLM agent. Best results are bold; second-best are underlined.}
\label{tab:covebench}
\small
\setlength{\tabcolsep}{5.2pt}
\begin{tabular}{lc cccccc}
\toprule
Method & LLM Agent & UAS $\uparrow$ & IFS $\uparrow$ & VRS $\uparrow$ & SEM $\uparrow$ & VQR $\uparrow$ & Avg. Rank $\downarrow$ \\
\midrule
\multicolumn{8}{l}{\textit{Open-Source Pixel Editors}} \\
VACE~\citep{jiang2025vace} & $-$ & 9.7 & 22.9 & 41.4 & 81.7 & 3.72 & 12.33 \\
InsV2V~\citep{cheng2024insv2v} & $-$ & 14.6 & 37.2 & 47.4 & 77.9 & 3.31 & 14.00 \\
ReCo~\citep{zhang2025reco} & $-$ & 24.4 & 54.2 & 47.4 & 70.0 & 3.15 & 15.00 \\
ICVE~\citep{liao2025icve} & $-$ & 25.8 & 53.1 & 54.0 & 71.0 & 3.28 & 14.00 \\
Lucy-Edit & $-$ & 26.0 & 50.9 & 58.7 & 86.1 & 3.69 & 10.67 \\
Ditto~\citep{bai2025ditto} & $-$ & 26.5 & 49.5 & 60.7 & 58.0 & 3.92 & 12.00 \\
Kiwi-Edit~\citep{lin2026kiwi} & $-$ & 29.0 & 53.9 & 56.1 & 79.5 & 3.67 & 11.33 \\
OmniWeaving~\citep{pan2026omniweaving} & $-$ & 30.1 & 57.2 & 61.8 & 85.1 & 3.66 & 10.67 \\
Bernini~\citep{bernini2026bernini} & $-$ & 65.3 & 82.8 & 80.6 & 89.3 & 4.05 & 6.00 \\
\midrule
\multicolumn{8}{l}{\textit{Commercial Pixel Editors}} \\
Kling 3.0 Omni & $-$ & 53.3 & 75.0 & 73.7 & \textbf{95.7} & 4.22 & 4.67 \\
HappyHorse 1.0 & $-$ & 55.2 & 76.5 & 84.5 & 92.7 & 4.39 & 4.67 \\
Wan2.7 & $-$ & 56.9 & 82.0 & 80.0 & 87.9 & \underline{4.41} & 5.33 \\
Seedance 2.0 & $-$ & 59.6 & 77.9 & 78.5 & \underline{95.1} & 4.21 & 4.33 \\
MiniMax H3 & $-$ & 62.0 & 78.7 & 81.0 & 91.4 & 4.11 & 5.67 \\
\midrule
\multicolumn{8}{l}{\textit{Agent-Driven Structured Editors}} \\
Causal Dioramas~\citep{shen2026causal} & Claude Opus 5.5 & \underline{79.8} & \underline{91.7} & \textbf{90.1} & 93.5 & 4.23 & \underline{3.00} \\
\rowcolor{themehighlight}
\textbf{Ours} & DeepSeek-V4.1-Flash & \textbf{83.9} & \textbf{95.7} & \underline{89.5} & 92.7 & \textbf{4.45} & \textbf{2.00} \\
\bottomrule
\end{tabular}
\end{table}

%% file: tables/tab_thinkv2v.tex
\begin{table}[t]
\centering
\caption{Quantitative results on ThinkV2V-Bench. Published baselines were scored with the deprecated Gemini-2.5-Pro-Preview; $\dagger$ denotes evaluation with the official prompt and parser under Gemini-3.1-Pro-Preview. Best results are bold; second-best are underlined.}
\label{tab:thinkv2v}
\small
\setlength{\tabcolsep}{4.2pt}
\begin{tabular}{lcccccc}
\toprule
Method & Global Style $\uparrow$ & Bg. Change $\uparrow$ & Local Change $\uparrow$ & Local Remove $\uparrow$ & Local Add $\uparrow$ & Overall $\uparrow$ \\
\midrule
Omni-Video~\citep{tan2025omnivideo} & 2.48 & 1.18 & 1.25 & 1.56 & 1.23 & 1.52 \\
InsViE~\citep{wu2025insvie} & 2.90 & 1.18 & 1.46 & 1.38 & 1.29 & 1.63 \\
VACE~\citep{jiang2025vace} & 1.77 & 1.91 & 1.95 & 2.07 & 1.48 & 1.83 \\
Ditto~\citep{bai2025ditto} & \textbf{3.83} & 1.36 & 1.97 & 1.39 & 1.57 & 2.01 \\
OpenVE-Edit~\citep{he2025openve} & 3.06 & 2.05 & 2.06 & 1.32 & 1.90 & 2.08 \\
ReCo~\citep{zhang2025reco} & 2.58 & 1.60 & 2.03 & \underline{2.71} & \underline{2.42} & 2.27 \\
Lucy-Edit & 2.84 & 2.01 & \underline{3.12} & 1.87 & 2.39 & 2.46 \\
ICVE~\citep{liao2025icve} & 2.90 & 1.99 & 2.98 & 2.23 & 2.36 & 2.52 \\
ThinkV2V~\citep{zhou2026thinkv2v} & \underline{3.74} & \underline{2.39} & 2.89 & 2.03 & 2.02 & \underline{2.61} \\
\midrule
\rowcolor{themehighlight}
\textbf{Ours}$^{\dagger}$ & 3.32 & \textbf{2.81} & \textbf{3.23} & \textbf{3.29} & \textbf{3.19} & \textbf{3.17} \\
\bottomrule
\end{tabular}
\end{table}

%% file: tables/tab_pcve.tex
\begin{table}[t]
\centering
\caption{Quantitative results on PCVE-RigidBench. Best and second-best results among general-purpose video editors are bold and underlined, respectively; VideoPhysEdit is a task-specific rigid-body editor.}
\label{tab:pcve}
\small
\setlength{\tabcolsep}{4.8pt}
\begin{tabular}{lcccccccc}
\toprule
\multirow{2}{*}{Method} & \multicolumn{3}{c}{Physical Edit Accuracy} & \multicolumn{5}{c}{Visual Fidelity} \\
\cmidrule(lr){2-4} \cmidrule(lr){5-9}
 & PES $\uparrow$ & TE $\downarrow$ & Mask IoU $\uparrow$ & FVD $\downarrow$ & PSNR $\uparrow$ & SSIM $\uparrow$ & LPIPS $\downarrow$ & CLIP $\uparrow$ \\
\midrule
\textcolor{gray}{No edit} & \textcolor{gray}{0.000} & \textcolor{gray}{143.13} & \textcolor{gray}{0.289} & \textcolor{gray}{249.68} & \textcolor{gray}{31.23} & \textcolor{gray}{0.974} & \textcolor{gray}{0.036} & \textcolor{gray}{0.957} \\
\midrule
\multicolumn{9}{l}{\textit{Task-Specific Physical Editor}} \\
VideoPhysEdit~\citep{yue2026videophysedit} & 0.492 & 55.57 & 0.480 & 204.92 & 28.38 & 0.925 & 0.098 & 0.929 \\
\midrule
\multicolumn{9}{l}{\textit{General-Purpose Video Editors}} \\
VACE~\citep{jiang2025vace} & \underline{$-0.042$} & 146.26 & \underline{0.273} & 1184.37 & 14.06 & 0.728 & 0.447 & 0.795 \\
Ditto~\citep{bai2025ditto} & $-0.120$ & 149.94 & 0.264 & 551.14 & 22.07 & 0.812 & 0.206 & 0.850 \\
MiniMax H3 & $-0.096$ & 152.00 & 0.250 & \underline{246.45} & 24.87 & \underline{0.870} & 0.127 & 0.906 \\
Seedance 2.5 & $-0.087$ & \underline{144.99} & 0.231 & 246.67 & \textbf{28.85} & \textbf{0.928} & \textbf{0.080} & \textbf{0.932} \\
\rowcolor{themehighlight}
\textbf{Ours} & \textbf{0.439} & \textbf{67.92} & \textbf{0.428} & \textbf{184.52} & \underline{25.26} & 0.833 & \underline{0.120} & \underline{0.928} \\
\bottomrule
\end{tabular}
\end{table}

%% file: tables/tab_agent_behavior.tex
\begin{table}[t]
\centering
\caption{Agent behavior, outer-loop verification, and average LLM API cost across all 1,067 videos under DeepSeek-V4.1-Flash rates. \textit{Recon.} reports one-time scene reconstruction cost per unique video; \textit{Edit} reports per-case editing cost.}
\label{tab:agent_behavior}
\small
\setlength{\tabcolsep}{5.5pt}
\begin{tabular}{lccccccc}
\toprule
Benchmark & Clips & 3D Code \% & Skip $I_0$ \% & Renders & Pass-2 Sel. \% & Recon.\ \$ & Edit\ \$ \\
\midrule
IVEBench-Short & 394 & 71.6 & 28.7 & 1.11 & 86.7 & 0.06 & 0.08 \\
CoVEBench & 237 & 94.5 & 5.9 & 1.09 & 54.5 & 0.06 & 0.14 \\
ThinkV2V-Bench & 307 & 85.7 & 0.0 & 1.11 & 87.9 & 0.06 & 0.13 \\
PCVE-RigidBench & 129 & 98.4 & 79.8 & 1.12 & 68.8 & 0.07 & 0.29 \\
\bottomrule
\end{tabular}
\end{table}

%% file: tables/tab_complexity_scaling.tex
\begin{table}[t]
\centering
\caption{CoVEBench performance grouped by the number of coupled edit operations per instruction across all 237 clips.}
\label{tab:complexity_scaling}
\small
\setlength{\tabcolsep}{9pt}
\begin{tabular}{lccccc}
\toprule
Edit Operations & Clips & UAS $\uparrow$ & IFS $\uparrow$ & VRS $\uparrow$ & SEM $\uparrow$ \\
\midrule
1 to 2 & 49 & 84.0 & 95.7 & 88.3 & 92.3 \\
3 & 55 & 84.9 & 94.6 & 90.9 & 95.4 \\
4 to 5 & 87 & 83.0 & 95.5 & 88.6 & 91.0 \\
6 to 9 & 46 & 84.6 & 97.1 & 90.5 & 93.1 \\
\midrule
\rowcolor{themehighlight}
\textbf{All CoVEBench} & \textbf{237} & \textbf{83.9} & \textbf{95.7} & \textbf{89.5} & \textbf{92.7} \\
\bottomrule
\end{tabular}
\end{table}

%% file: sections/5_conclusion.tex
\section{Conclusion}
\label{sec:conclusion}

We presented a code-centric framework that shifts instruction-guided video editing from pixel-space mapping to editing executable 3D scene code.
Representing a video as a reusable Blender scene program paired with its first frame separates scene structure from appearance and exposes video editing directly to general LLM coding agents with no video-editing training.
A two-loop workflow combines targeted scene repair, open-ended Python editing, conditional first-frame updates, and visual verification over an external video renderer.
Experiments across IVEBench-Short, CoVEBench, ThinkV2V-Bench, and PCVE-RigidBench show stronger instruction compliance, compositional control, and physical accuracy than existing pixel-space baselines.